\documentclass[lettersize,journal]{IEEEtran}
\usepackage{amsmath,amsfonts}
\usepackage{algorithmic}
\usepackage{algorithm}
\usepackage{array}
\usepackage[caption=false,font=normalsize,labelfont=sf,textfont=sf]{subfig}
\usepackage{textcomp}
\usepackage{stfloats}
\usepackage{url}
\usepackage{verbatim}
\usepackage{graphicx}
\usepackage{cite}
\usepackage{booktabs}
\usepackage{multirow}
\usepackage{pifont}
\usepackage{float}
\newcommand{\cmark}{\ding{51}}
\newcommand{\xmark}{\ding{55}}
\begin{document}

\title{Morph-VTON:Morphology-aware Virtual Try-on for Individualized Garment Adaptation}

\author{Tongze Wang, Jing Zhang\\
        \normalsize East China University of Science and Technology
\thanks{ Corresponding author: Jing Zhang (jingzhang@ecust.edu.cn)}
}

\markboth{Journal of \LaTeX\ Class Files,~Vol.~14, No.~8, August~2021}%
{Shell \MakeLowercase{\textit{et al.}}: A Sample Article Using IEEEtran.cls for IEEE Journals}


\maketitle

\begin{abstract}

The same garment can drape differently even on wearers of similar height and weight because their body proportions and local contours can differ. We propose Morph-VTON, a diffusion-based framework that uses 3D body geometry estimated from a single image to capture these wearer-specific variations in silhouette and folds while preserving the reference garment’s cut and visual details. Its Multi-scale Morphology-aware Adapter encodes depth and surface normals rendered from the estimated mesh and injects their features into the denoising network at multiple resolutions, providing spatial cues about overall proportions and local surface orientation. The Human–Garment Semantic Interaction module then uses bidirectional attention to update reference garment features through interaction with these geometry-informed person features. This allows the synthesized garment to reflect local body contours while retaining the characteristic silhouette of a fitted or loose cut. Morph-VTON achieves the lowest FID and KID among the state-of-the-art methods in both paired and unpaired settings on VITON-HD and across all three garment categories on DressCode. In a user study with 63 participants, Morph-VTON achieved a 67.3\% selection rate for Morphology Adaptation, significantly higher than the strongest current baseline. The source code for Morph-VTON is available at: https://github.com/JingVIPLab/Morph-VTON.

\end{abstract}

\begin{IEEEkeywords}
Virtual try-on, individualized garment adaptation, multi-scale morphology-aware adapter, human–garment semantic interaction.
\end{IEEEkeywords}

\begin{figure*}[!t]
\centering
\vspace{0.2cm}
\includegraphics[width=1.0\textwidth]{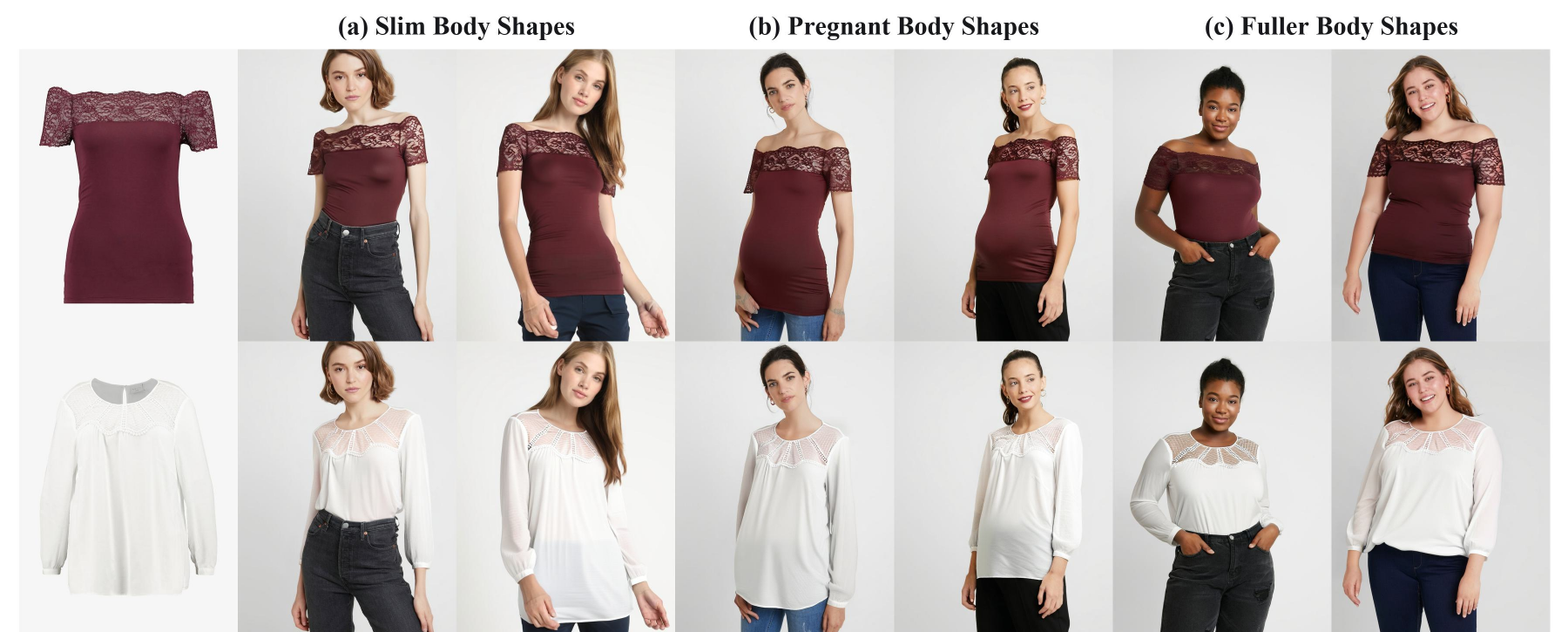}
\vspace{-0.2cm}
\caption{Visualization of morphology-aware virtual try-on results.
 Try-on results of the same garment across diverse human morphologies, demonstrating the ability of Morph-VTON to generate body-aware garment adaptations according to individual body structures.Please zoom in for more details.}
\label{fig:teaser}
\end{figure*}
\section{Introduction}
\IEEEPARstart{V}{irtual} try-on (VTON) aims to synthesize a realistic image of a target person wearing a reference garment while preserving the person's identity and the garment's appearance. Although image-based try-on has progressed from explicit garment warping~\cite{viton,cpvton} and flow-based alignment~\cite{clothflow,pfafn,gpvton} to high-resolution synthesis~\cite{hrviton} and diffusion-based generation~\cite{tryondiffusion}, capturing how the same garment drapes on an individual wearer remains a challenge. Even people of similar height and weight can differ in torso proportions and local body contours, which can affect where a garment follows the body and where it forms folds. For example, Figure~1(b) illustrates variation within a single body-shape group. The same burgundy top appears relatively smooth over the abdomen of the wearer on the left and forms visible folds across the lower abdomen of the wearer on the right. This observation motivates us to study \emph{individualized garment adaptation}: synthesizing the same reference garment on different wearers so that its silhouette and folds reflect each wearer's body shape while its cut and visual details remain faithful to the reference.

Recent fit-aware VTON methods use garment size, body measurements, or fit attributes to guide synthesis. COTTON~\cite{cotton} models how garment size affects the resulting fit, while FIT~\cite{fit} uses body and garment measurements to learn how fit varies across human--garment combinations. Size and measurement conditions convey the relative dimensions of the garment and its wearer, but a given set of measurements can correspond to different local body shapes. Two wearers with similar waist circumferences, for example, can differ in how far the abdomen projects and where its curvature is most pronounced. The circumference alone leaves this aspect of the surface geometry unspecified. Such differences matter when synthesizing how a top drapes or over each wearer.

Work on 3D clothing deformation has modeled garment shape as a function of body shape, pose, and garment style~\cite{tailornet}. A 3D body surface provides a spatial representation of these local differences. Anthropometric studies describe torso shape in terms of body proportions and local contours~\cite{torso,parker2021}, and parametric body models such as SMPL~\cite{smpl} represent variations in body shape and pose on a common mesh. Monocular human mesh recovery methods~\cite{hmr} estimate these parameters from a single RGB image, providing an estimate of the wearer's 3D body surface. Projecting the estimated surface into the image plane yields geometric cues that capture the wearer's overall proportions and local surface orientation at corresponding image locations.

Knowing where the wearer’s body surface curves or protrudes can help a try-on model determine where a reference garment may follow the body and where it may hang more loosely. To use these local shape cues for individualized garment adaptation, we propose Morph-VTON, a diffusion-based framework that conditions garment synthesis on the wearer’s estimated 3D geometry. The Multi-scale Morphology-aware Adapter encodes depth and surface normals rendered from the estimated body mesh and injects the resulting features into the denoising network. This gives the person representation access to the wearer's geometry. To make garment synthesis responsive to that geometry, the Human--Garment Semantic Interaction module exchanges information between the geometry-conditioned person representation and the reference garment representation. The updated garment features then guide the denoising process, allowing the model to adapt the garment's silhouette to the wearer while retaining its characteristic cut and appearance. We evaluate Morph-VTON on VITON-HD and DressCode and show that it outperforms current state-of-the-art methods on most metrics.

Our main contributions are as follows.
\begin{itemize}
    \item We introduce Morph-VTON for individualized garment adaptation. By conditioning synthesis on 3D body shape estimated from a single person image, the framework models how the same reference garment drapes and wrinkle effect of clothing across wearers, including those within the same broad body-shape category.

    \item We design a Multi-scale Morphology-aware Adapter that separately encodes depth and surface normals from the estimated body mesh and fuses their features at multiple scales. This gives the denoising network spatial guidance on the wearer’s overall proportions and local surface contours, helping it render a garment silhouette that reflects the individual’s body shape.

    \item We develop a Human--Garment Semantic Interaction module that uses bidirectional attention to refine reference garment features through interaction with geometry-conditioned person features. This helps the model capture how the garment drapes over the wearer’s local contours while preserving its characteristic cut and visual details.
\end{itemize}

\section{Related Work}

\subsection{Garment Conditioning in Diffusion-Based Virtual Try-On}

Diffusion-based virtual try-on methods differ in how they represent the reference garment and align its appearance with the target person during denoising. DCI-VTON~\cite{dci} retains an explicit alignment step, using appearance flow to warp the reference garment before passing it to a diffusion inpainting model. TryOnDiffusion~\cite{tryondiffusion} uses a pair of U-Nets and cross-attention to align garment features implicitly as the try-on image is synthesized. LaDI-VTON~\cite{ladi} takes a different approach to appearance conditioning: it maps visual garment features to pseudo-word embeddings that condition a latent diffusion model. These designs illustrate how garment information can enter synthesis through warped pixels, spatial features, or text embeddings.

For transferring local garment details, a central question is how the denoising network associates features of the reference garment with the corresponding regions of the target person. StableVITON~\cite{stableviton} learns these semantic correspondences in latent space. OOTDiffusion~\cite{oot} extracts spatial features with a dedicated garment branch and fuses them into the denoising U-Net through self-attention. Related work has explored fine-grained garment representations~\cite{tryonadapter,itamdt} and the alignment and fusion of person and garment features across scales~\cite{maviton}. SCW-VTON uses a global shape constraint to guide garment warping~\cite{scw}. SPM-Diff uses target-person depth and normals to supervise garment-to-person point correspondences~\cite{spmdiff}, while Morph-VTON encodes the estimated body surface to condition person features and refine garment features during denoising. These methods improve garment detail preservation by aligning reference features with the target person, although the influence of individual body shape on the garment’s silhouette often remains implicit.

\subsection{Fit Control and Body-Shape Modeling in Virtual Try-On}

Building on methods that condition synthesis on garment appearance, fit-aware approaches also model how a garment fits a particular wearer. COTTON~\cite{cotton} uses garment landmarks to guide deformation, allowing garment size to be adjusted on a given wearer. SiCo~\cite{sico} gives users interactive control over garment size, while FitControler~\cite{fitcontroler} uses a categorical fit label to predict a body--garment layout that guides synthesis. A complementary problem arises when the reference garment is held fixed and the wearer changes: differences in body shape can alter how the same garment drapes. FIT~\cite{fit} addresses this relationship through a dataset that pairs diverse body--garment combinations with measurements of both the wearer and the garment, supporting measurement-conditioned try-on. FitVTON~\cite{fitvton} represents body and garment size through structured text prompts and learns how fit varies across wearers from physically simulated try-on triplets.

Existing virtual try-on methods align garments with the target body, preserve their appearance during synthesis, and use size or fit conditions to control how they are worn. A remaining challenge is to capture how the same garment drapes on wearers whose overall measurements are similar but whose local body contours differ. This motivates Morph-VTON, a diffusion framework for individualized garment adaptation. It uses 3D body geometry estimated from a single image to guide denoising at multiple scales. The resulting person features refine the garment representation so that its silhouette and folds reflect the wearer’s local contours while preserving the reference garment’s cut and visual details.

\section{Method}

\begin{figure*}[!t]
\centering
\includegraphics[width=0.80\textwidth]{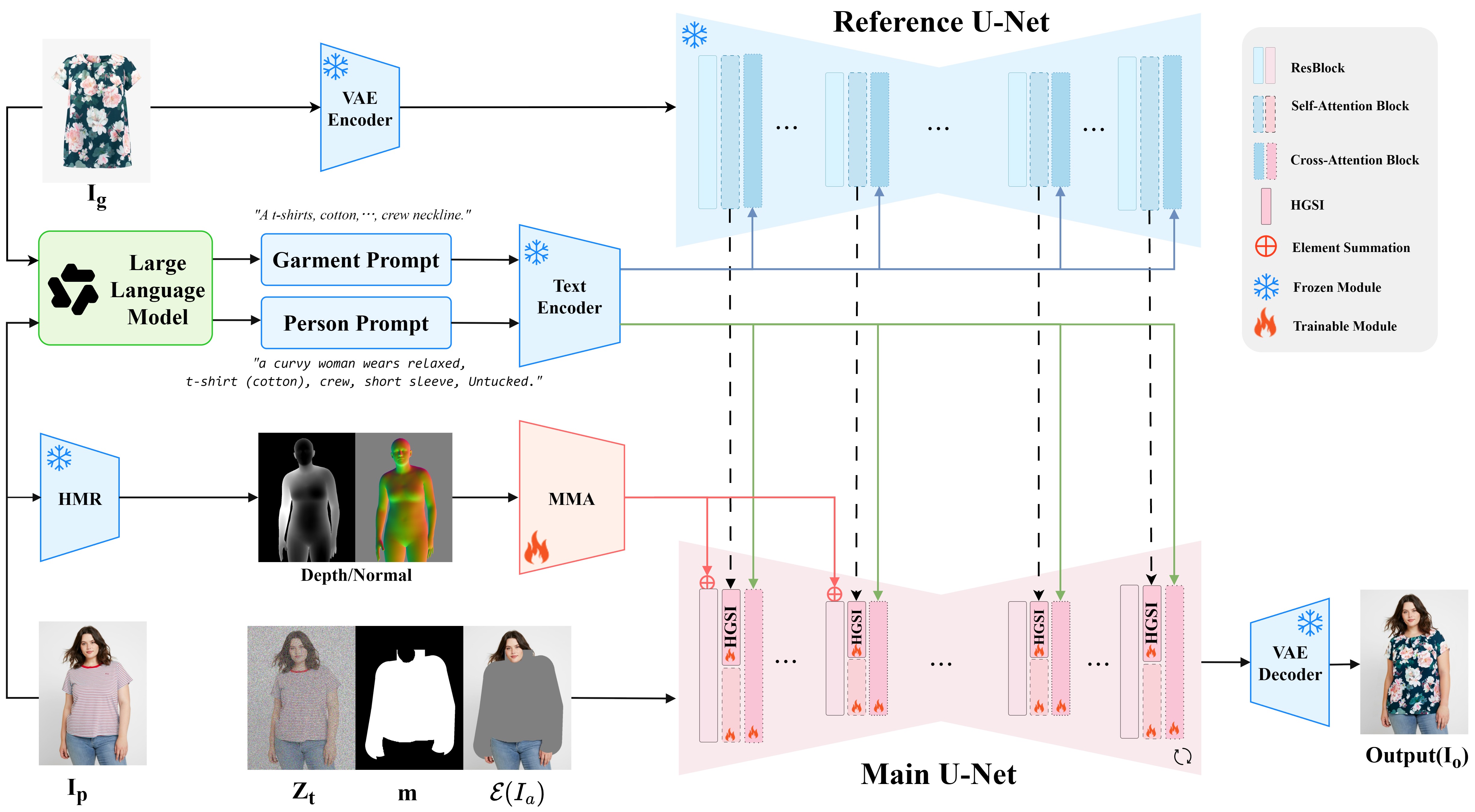}
\caption{Overview of Morph-VTON. Given a target person image and a reference garment image, Morph-VTON integrates visual, textual, and geometric conditions into the latent diffusion process to generate a try-on image that preserves garment appearance while adapting to the target person's individual body morphology. 
 }
\label{fig:architecture}
\end{figure*}
\subsection{Overview}
Given a target person image \(I_p\in\mathbb{R}^{3\times H\times W}\) and a reference garment image \(I_g\in\mathbb{R}^{3\times H\times W}\), Morph-VTON aims to generate a try-on image \(I_o\) that preserves the appearance of the reference garment while adapting it to the target person’s body morphology. As illustrated in Fig. 2, we adopt a dual-branch latent diffusion architecture: the Reference U-Net extracts multi-scale garment features, while the Main U-Net combines them with person conditions during denoising. Specifically, a garment mask \(m\in\{0,1\}^{1\times H\times W}\) masks the region to be replaced in \(I_p\), yielding a clothing-agnostic person image \(I_a\). At each denoising step, the current latent \(z_t\), the downsampled mask, and the VAE encoding \(\mathcal{E}(I_a)\) are concatenated along the channel dimension and fed to the Main U-Net. Multi-scale features from the Reference U-Net participate in generation at the corresponding attention layers.

We construct textual conditions for both training and inference. Following the prompt construction strategy of PromptDresser\cite{promptdresser} ,a vision-language model extracts relevant person and garment attributes into predefined JSON fields, guided by a few examples. Fixed templates then convert these attributes into separate person and garment prompts. Specifically, the person prompt combines attributes from both person and garment JSON files, whereas the garment prompt is derived solely from the garment JSON. Both prompts are encoded as semantic conditions for denoising. The resulting text descriptions summarize coarse-grained person and garment attributes. To complement these textual descriptions with spatial cues about the wearer's body shape, we use HMR~2.0~\cite{4dhumans} to estimate a 3D body mesh from the target person image $I_p$. We render an image-aligned depth map $D$ and surface normal map $N$ from this mesh, forming the geometric condition $G=\{D,N\}$.

The Multi-scale Morphology-aware Adapter (MMA) converts \(G\) into geometric residuals that are injected into the Main U-Net, providing its person features with information about the target body shape. The Human–Garment Semantic Interaction (HGSI) module uses these features to refine the garment representations supplied by the Reference U-Net. The Main U-Net predicts noise at each step, the sampler updates the latent accordingly, and the VAE decodes the final latent into the try-on image \(I_o\).

\subsection{Multi-scale Morphology-aware Adapter}

To incorporate individualized human morphology into the diffusion generation process, we propose a Multi-scale Morphology-aware Adapter (MMA), which transforms explicit human geometry into hierarchical morphology-aware features. MMA independently encodes different geometric modalities, fuses their features at corresponding scales, and injects the fused representations into intermediate layers of the Main U-Net, providing explicit human morphology guidance for garment generation while preserving the original network structure.

\textbf{Multi-scale Feature Modeling.} To independently extract features from different geometric modalities \cite{t2iadapter}, MMA employs two geometry encoders with identical architectures but independent parameters to process the depth and normal maps, respectively. The two encoders extract multi-scale features from their corresponding geometric inputs, forming hierarchical representations of human geometry.

Since human morphology involves not only local surface variations but also spatial relationships among different body regions, MMA incorporates spatial self-attention into the multi-scale features of both geometry branches. Different attention mechanisms are adopted according to feature resolution. At the 1/8 and 1/16 scales, window-based self-attention with a window size of 8×8 is employed to model local spatial relationships with reduced computational overhead. At the 1/32 scale, global self-attention captures long-range dependencies across different body regions. The two attention mechanisms are formulated as follows:

{\small
\begin{equation}
\label{eq:window_sa}
\operatorname{WindowSA} = \operatorname{Concat}_{i=1}^{n_s} \left[
\operatorname{Softmax}\left( \frac{Q_{q,i}^s (K_{q,i}^s)^\top}{\sqrt{d}} \right) V_{q,i}^s
\right]
\end{equation}
}

{\small
\begin{equation}
\label{eq:global_sa}
\operatorname{GlobalSA} = \operatorname{Softmax}\left( \frac{Q_q^s (K_q^s)^\top}{\sqrt{d}} \right) V_q^s
\end{equation}
}

where \(q\) denotes the geometric modality, \(Q\), \(K\), and \(V\) denote the query, key, and value, respectively, and \(d\) is their feature dimensionality. Window attention operates within local windows, whereas global attention computes interactions across all spatial positions.

At each scale, a residual convolutional block first extracts geometric features, followed by window-based or global self-attention. The attention output is linearly projected, scaled by a learnable coefficient \(\gamma\), and added to the input of the attention module. Subsequently, independent \(1\times1\) convolutions project the depth and normal features at each scale into a shared feature space, where they are combined through element-wise addition to obtain unified multi-scale morphology features.

To incorporate the fused geometric features into the pretrained diffusion network, MMA adopts a zero-initialized residual injection strategy \cite{controlnet}. At each scale, a zero-initialized \(1\times1\) convolution maps the fused features to geometry residuals matching the corresponding Main U-Net features. The residuals are then added element-wise to those features. Zero initialization ensures that the geometry residuals are initially zero, thereby preserving the pretrained network's original feature transformations. During training, MMA progressively learns to incorporate human geometric conditions into the generation features without modifying the Main U-Net input structure.

Through independent geometric modality encoding, multi-scale spatial attention, and zero-initialized residual injection, MMA transforms explicit human geometry into hierarchical morphology-aware conditions. The injected residuals propagate through the Main U-Net, providing its person features with spatial cues about the wearer. HGSI reads these geometry-conditioned features to update the reference garment representation before it is used by the denoising attention layer.
\begin{figure}[!t]
\centering
\includegraphics[width=\linewidth]{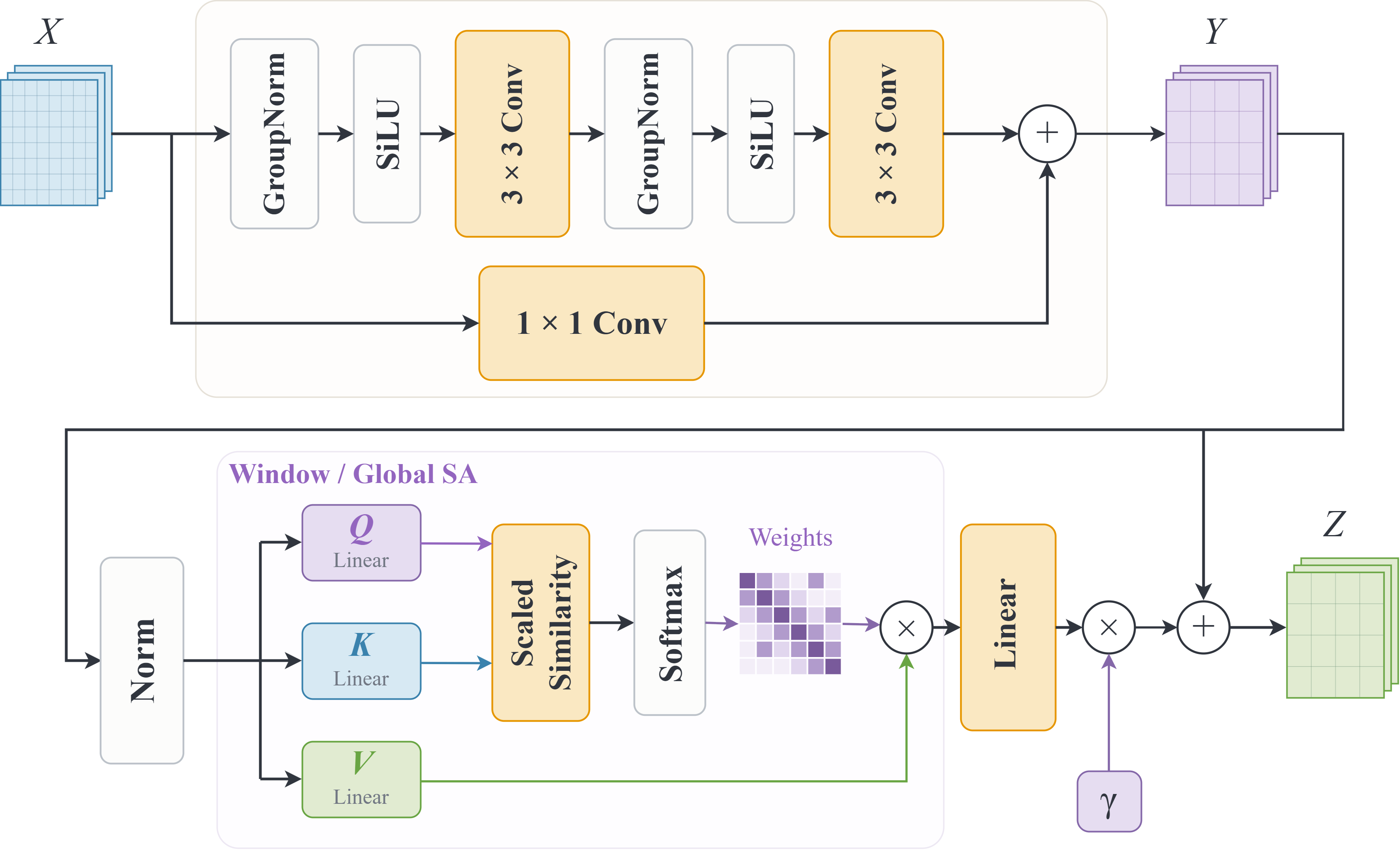}
\caption{Detailed structure of the MMA module.}
\label{fig:mma}
\end{figure}

\subsection{Human-Garment Semantic Interaction}

The garment features extracted by the Reference U-Net primarily represent the appearance and structural attributes of the reference garment, but do not sufficiently model their relationships with the target human features. To address this limitation, we propose a Human–Garment Semantic Interaction (HGSI) module, which extracts key semantic information from human and garment features using learnable query vectors and establishes semantic associations between the two modalities through bidirectional cross-attention. Subsequently, spatial cross-attention incorporates the interacted semantic information into the spatial garment features, enabling garment representations to adaptively adjust to the characteristics of the target individual while preserving the appearance and structural attributes of the reference garment.

\textbf{Query-Guided Semantic Feature Extraction.} At the \(l\)-th diffusion layer, HGSI module takes the human features \(F_p^l\) from the Main U-Net and the garment features \(F_g^l\) from the Reference U-Net as inputs. The geometric information injected by MMA propagates through the Main U-Net feature stream, so the human features at the current layer contain morphology-related information about the target individual, providing a basis for subsequent human–garment semantic interaction.

To extract representative semantic information from spatial features, we introduce learnable queries \(Q_p\) and \(Q_g\) for the human and garment modalities, respectively, and aggregate relevant information from the corresponding features through query-guided attention.This process is formulated as follows:
\begin{equation}
\label{eq:query_guided}
S_m^l =
\operatorname{Softmax}
\left(
\frac{Q_m(K_m^l)^\top}{\sqrt{d}}
\right)V_m^l,
\quad m\in\{p,g\}.
\end{equation}

The \(K_m^l\) and \(V_m^l\) are obtained by linearly projecting the corresponding input features, \(d\) denotes the attention feature dimension, and \(S_p^l\) and \(S_g^l\) represent the extracted human and garment semantic representations, respectively. These compact semantic representations are used for subsequent cross-modal interaction.

\textbf{Bidirectional Semantic Interaction.} Although the independently extracted semantic features capture representative information from the human and garment modalities, they are insufficient to explicitly establish correspondences between human characteristics and garment attributes. To address this issue, we introduce bidirectional multi-head cross-attention to facilitate semantic information exchange between the two modalities. Specifically, the human and garment semantic features each serve as queries, while the other modality provides the keys and values: 
\begin{equation}
\label{eq:human_interaction}
\hat{S}_p^l =
S_p^l+
\operatorname{MCA}
\left(S_p^l,S_g^l,S_g^l\right).
\end{equation}
\begin{equation}
\label{eq:garment_interaction}
\hat{S}_g^l =
S_g^l+
\operatorname{MCA}
\left(S_g^l,S_p^l,S_p^l\right).
\end{equation}

 \(\operatorname{MCA}(Q,K,V)\) denotes the multi-head cross-attention operation, in which the first input serves as the query and the remaining inputs serve as the key and value, respectively. The representations \(\hat S_p^l\) and \(\hat S_g^l\) denote the interacted human and garment semantic features, respectively. The residual connections preserve the original semantic information while incorporating complementary information from the other modality. Through this bidirectional interaction, the human semantic representations incorporate garment appearance and structural information, while the garment semantic representations incorporate characteristics of the target individual.

\textbf{Garment Feature Enhancement and Injection. }After bidirectional semantic interaction, the updated human and garment semantic features are concatenated to form a joint semantic representation. To incorporate this semantic information into the spatial garment features, we introduce spatial cross-attention, using the original garment features as queries and the concatenated semantic representation as keys and values. This allows each spatial position of the garment features to selectively aggregate relevant human and garment semantic information. The spatial cross-attention is applied as follows:
\begin{equation}
\label{eq:spatial_ca}
\resizebox{0.9\columnwidth}{!}{$\displaystyle
A_{\mathrm{sca}}^l =
\operatorname{Softmax}\left(
\frac{(F_g^l W_s^Q)
\left([\hat{S}_p^l;\hat{S}_g^l]W_s^K\right)^\top}
{\sqrt{d_h}}
\right)
\cdot
\left([\hat{S}_p^l;\hat{S}_g^l]W_s^V\right)
$}
\end{equation}

Subsequently, the output of spatial cross-attention is processed by a feed-forward network and a zero-initialized linear projection and then added to the original garment features through a residual connection.
\begin{equation}
\label{eq:garment_feature_update}
F_{g,\mathrm{aligned}}^l =
F_g^l+
W_{\mathrm{zero}}
\left(
\operatorname{FFN}(A_{\mathrm{sca}}^l)
\right).
\end{equation}

Here, \(F_{g,\mathrm{aligned}}^l\) denotes the final output of HGSI module, representing the spatial garment features refined under the guidance of target human semantics. Zero initialization helps preserve the stability of the original garment feature pathway at the beginning of training, allowing the model to progressively learn how human semantic information modulates garment representations. The HGSI module refined garment features are then incorporated into the subsequent self-attention computation in the Main U-Net. Specifically, the normalized human features serve as queries, while the concatenation of normalized human features and HGSI-refined garment features provides the keys and values:
\begin{equation}
\label{eq:main_unet_attention}
\begin{aligned}
\bar F_p^l &= \operatorname{LN}(F_p^l),\\
C^l &= [\bar F_p^l;F_{g,\mathrm{aligned}}^l],\\
H_1^l &= F_p^l+
\operatorname{Attn}_1(\bar F_p^l,C^l,C^l).
\end{aligned}
\end{equation}
Here, \(H_1^l\) denotes the human features after the self-attention update at the current layer. These features are subsequently processed by the text cross-attention layer, which incorporates high-level semantic guidance from the text embedding \(T\). The resulting features then undergo the remaining computations of the current layer and are propagated to the next Main U-Net layer for subsequent denoising.

Through query-guided semantic extraction, bidirectional cross-attention, and spatial feature enhancement, HGSI module incorporates target human characteristics into garment representation refinement. The subsequent self-attention and text cross-attention layers in the Main U-Net further model spatial dependencies and incorporate textual guidance. Together, these components enable the generated garment to adapt to individual-specific human morphology while preserving the appearance and structural attributes of the reference garment.
\begin{figure}[!t]
\centering
\includegraphics[width=\linewidth]{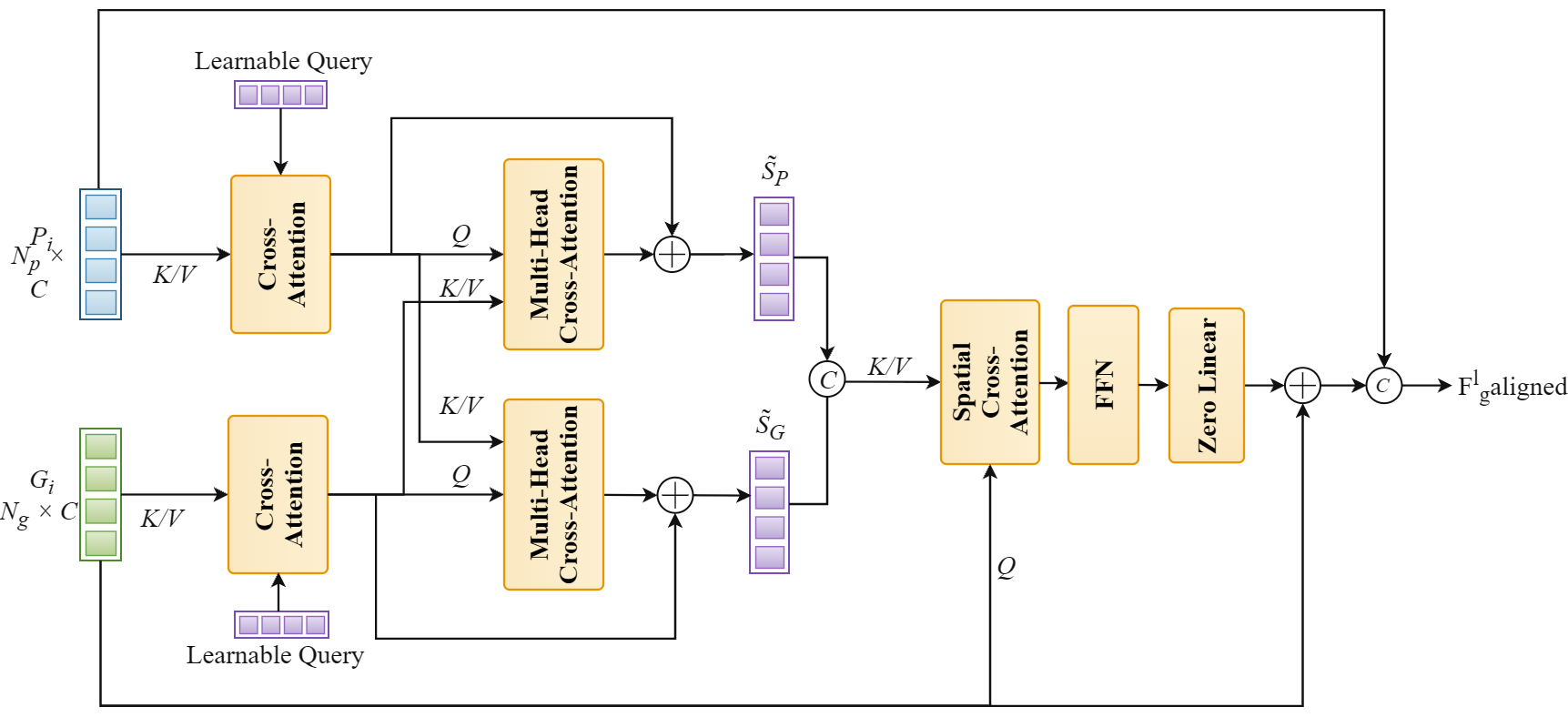}
\caption{Architecture of the Human-Garment Semantic Interaction module. }
\label{fig:hgsi}
\end{figure}

\subsection{Training Objective}
During training, we follow the standard optimization objective of latent diffusion models and optimize the conditional diffusion model using only the noise prediction loss. Given the latent representation \(z_0\) of the target try-on image, Gaussian noise is added according to a randomly sampled timestep \(t\) to obtain the noisy latent representation \(z_t\). The model is trained to predict the injected noise under multiple conditioning signals:

\begin{equation}
\mathcal{L}_{\mathrm{diff}} =
\mathbb{E}_{z_0,\epsilon,t}
\left[
\left\|
\epsilon -
\epsilon_\theta
\left(
[z_t;m;E(I_a)],t,\mathcal{C}
\right)
\right\|_2^2
\right]
\end{equation}

where \(\epsilon\sim\mathcal{N}(0,1)\) denotes the sampled Gaussian noise, and \(\epsilon_\theta(\cdot)\) represents the denoising network. The concatenated tensor \([z_t;m;E(I_a)]\) forms the spatial input to the Main U-Net, while \(\mathcal{C}\) denotes the additional conditioning signals, including HGSI-refined multi-scale garment features, morphology-aware residuals from MMA, and textual embeddings.

\section{Experiment}

\subsection{Experimental Settings}
We evaluate Morph-VTON on the official splits of VITON-HD~\cite{vitonhd} and DressCode~\cite{dresscode}, reporting DressCode results separately for upper-body garments, lower-body garments, and dresses. We initialize the garment reference branch from SDXL~\cite{sdxl} and the denoising branch from SDXL-Inpainting. We freeze all pretrained diffusion weights except those of the self-attention and cross-attention layers in the Main U-Net, which are fine-tuned together with MMA and HGSI at a resolution of 1024 × 768. Person- and garment-related attributes are extracted using Qwen2.5-VL-72B-Instruct~\cite{qwen}. For paired evaluation, we report SSIM~\cite{ssim}, LPIPS~\cite{lpips}, FID~\cite{fid}, and KID~\cite{kid}. For unpaired evaluation, we report FID and KID. Further training and inference details are provided in the supplementary material.

\begin{figure*}
\centering
\includegraphics[height=0.55\textheight]{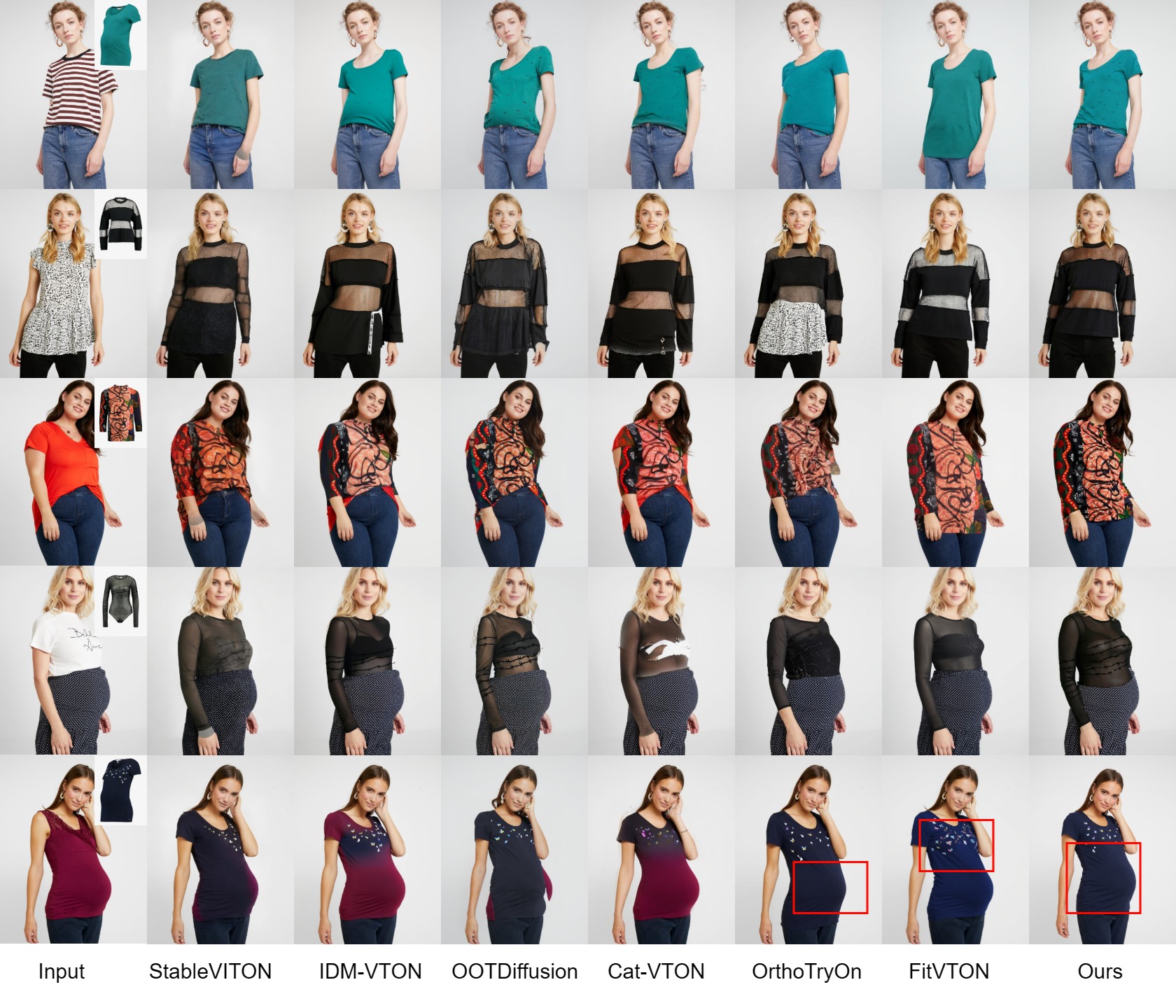}
\caption{Qualitative comparison with baselines trained on VITON-HD dataset. The results demonstrate differences among methods in garment appearance preservation, body-aware adaptation, and local structural consistency under diverse human morphologies and garment conditions. Please zoom in for more details.}
\label{fig:qualitative}
\end{figure*}
\subsection{Qualitative Comparison}

\begin{figure*}
\centering
\includegraphics[width=0.80\textwidth]{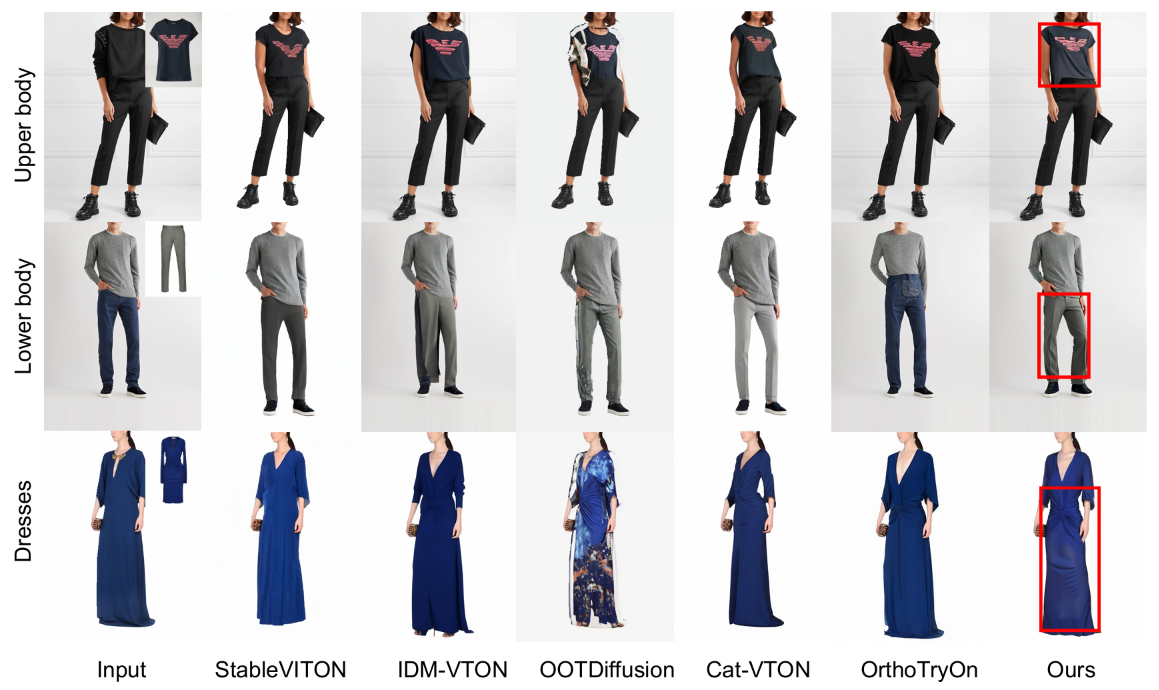}
\caption{Qualitative comparison with baselines trained on DressCode dataset.We see that Morph-VTON outperforms others in generating authentic images and preserving fine-grained details of garment. Best viewed in zoomed, color monitor.Please zoom in for more details.}
\label{fig:qualitative2}
\end{figure*}
Figure~\ref{fig:qualitative} compares unpaired try-on results among Morph-VTON and some SOTA methods on VITON-HD. As can be seen from the experimental results, existing methods can generate visually realistic try-on images but still exhibit limitations in preserving garment details and adapting garments to individual body morphology. For  example, the black semi-sheer top in the fourth row illustrates two aspects of garment adaptation in the same region: the shape of the top across the abdomen and the visibility of its horizontal bands. The tops generated by IDM-VTON~\cite{idm} and OOTDiffusion appear flatter across the abdomen than the contour visible in the target image. CatVTON~\cite{catvton} produces a light patch that interrupts the band pattern, while the bands are less distinct in the results of OrthoTryOn~\cite{orthotryon} and FitVTON. In the Morph-VTON result, the top follows the visible abdominal contour, and the horizontal bands remain distinguishable across the semi-sheer fabric. This shows that Morph-VTON can better coordinate garment structure with the target person's body morphology while preserving the reference garment appearance, producing more natural and personalized try-on results.

To further evaluate the model's performance across different garment categories, we conduct additional qualitative comparisons on the DressCode dataset as illustrated in  Fig. \ref{fig:qualitative2}. This dataset covers three categories—upper-body garments, lower-body garments, and dresses—enabling the evaluation of generation performance across diverse garment structures.  From the experimental results presented, Morph-VTON consistently preserves the key appearance characteristics of reference garments across categories while producing natural local folds, garment silhouettes, and draping effects. Taking the dress example as an illustration, which illustrates how local changes in drape can coexist with the garment's overall cut. The reference dress has an overlapping waist detail and a relatively straight skirt. Several baselines produce a skirt that widens more noticeably toward the hem, giving the dress a more pronounced A-line shape. Morph-VTON retains the straighter cut and the overlap at the waist, while local folds give way to a more vertical drape below the waist.

\subsection{Quantitative Comparison}
\begin{table*}[!t]
\centering
\footnotesize
\setlength{\tabcolsep}{7pt}
\renewcommand{\arraystretch}{1.12}
\caption{Quantitative comparisons on the VITON-HD dataset under paired and unpaired settings.
The best and second-best results are highlighted in bold and underlined, respectively.
The $^{*}$ marker indicates results reported in the original publications.}
\label{tab:vitonhd_comparison}

\begin{tabular}{llcccccc}
\toprule
\multirow{2}{*}{Method}
& \multirow{2}{*}{Venue}
& \multicolumn{4}{c}{Paired}
& \multicolumn{2}{c}{Unpaired} \\
\cmidrule(lr){3-6}
\cmidrule(lr){7-8}
& & SSIM$\uparrow$ & LPIPS$\downarrow$ & FID$\downarrow$ & KID$\downarrow$ & FID$\downarrow$ & KID$\downarrow$ \\
\midrule
StableVITON~\cite{stableviton} & CVPR'24 & 0.852 & 0.171 & 8.798 & 2.381 & 11.114 & 2.66 \\
IDM-VTON~\cite{idm} & ECCV'24 & 0.864 & 0.103 & 6.691 & 0.793 & \underline{9.147} & 1.29 \\
OOTDiffusion~\cite{oot} & AAAI'25 & 0.840 & 0.115 & 9.032 & 1.822 & 12.076 & 2.71 \\
PromptDresser~\cite{promptdresser} & ICCV'25 & 0.853 & 0.115 & 8.540 & \underline{0.670} & 15.346 & \underline{1.08} \\
CatVTON~\cite{catvton} & ICLR'25 & 0.867 & 0.187 & 8.909 & 3.572 & 11.760 & 3.99 \\
OrthoTryOn~\cite{orthotryon} & ECCV'26 & 0.857 & 0.189 & 9.316 & 3.796 & 11.491 & 3.90 \\
FitVTON~\cite{fitvton} & arXiv'26 & \textbf{0.914} & \textbf{0.075} & \underline{6.221} & 1.916 & 12.778 & 4.01 \\
Fit-VTO$^{*}$~\cite{fit} & SIGGRAPH'26 & 0.833 & \underline{0.087} & 9.320 & \underline{0.670} & -- & -- \\
PROMO$^{*}$~\cite{promo} & CVPR'26 & 0.861 & 0.111 & 6.890 & 1.490 & 9.903 & 1.92 \\
\midrule
\textbf{Morph-VTON (Ours)} & -- & \underline{0.885} & 0.106 & \textbf{5.204} & \textbf{0.218} & \textbf{8.432} & \textbf{0.46} \\
\bottomrule
\end{tabular}
\end{table*}

\begin{table*}[t]
\centering
\footnotesize
\caption{Quantitative comparison results on three sections of the DressCode dataset, including dresses, upper-body, and lower-body garments. Boldface indicates the best result, while underlining denotes the second-best result.}
\label{tab:dresscode_comparison}
\setlength{\tabcolsep}{5pt}
\renewcommand{\arraystretch}{1.12}
\begin{tabular}{llcccccccccccc}
\toprule
\multirow{2}{*}{Method}
& \multirow{2}{*}{Venue}
& \multicolumn{4}{c}{Upper\_body}
& \multicolumn{4}{c}{Lower\_body}
& \multicolumn{4}{c}{Dresses}\\
\cmidrule(lr){3-6}
\cmidrule(lr){7-10}
\cmidrule(lr){11-14}
& & SSIM$\uparrow$
& LPIPS$\downarrow$
& FID$\downarrow$
& KID$\downarrow$
& SSIM$\uparrow$
& LPIPS$\downarrow$
& FID$\downarrow$
& KID$\downarrow$
& SSIM$\uparrow$
& LPIPS$\downarrow$
& FID$\downarrow$
& KID$\downarrow$ \\
\midrule
StableVITON~\cite{stableviton}
& CVPR'24
& 0.908 & 0.098 & 17.45 & 4.28
& 0.891 & 0.142 & 19.32 & 4.25
& 0.851 & 0.141 & 18.83 & 4.28 \\

IDM-VTON~\cite{idm}
& ECCV'24
& 0.924 & \underline{0.052} & \underline{7.94} & 1.09
& 0.899 & 0.076 & \underline{9.44} & \underline{1.80}
& 0.858 & 0.110 & \underline{8.60} & \underline{1.36} \\

OOTDiffusion~\cite{oot}
& AAAI'25
& 0.898 & 0.074 & 30.05 & 15.49
& 0.879 & 0.132 & 30.29 & 9.03
& 0.829 & 0.138 & 22.95 & 7.53 \\

CatVTON~\cite{catvton}
& ICLR'25
& \textbf{0.945} & 0.057 & 16.43 & 2.74
& \textbf{0.945} & \textbf{0.053} & 16.38 & 4.20
& \textbf{0.924} & \textbf{0.074} & 12.89 & 2.19 \\

OrthoTryOn~\cite{orthotryon}
& ECCV'26
& 0.887 & 0.181 & 18.24 & 7.33
& 0.851 & 0.220 & 19.18 & 7.64
& 0.875 & 0.164 & 9.94 & 2.88 \\
\midrule
\textbf{Morph-VTON (Ours)}
& --
& \underline{0.941} & \textbf{0.051} & \textbf{7.42} & \textbf{0.40}
& \underline{0.924} & \underline{0.072} & \textbf{8.82} & \textbf{0.85}
& \underline{0.889} & \underline{0.089} & \textbf{8.59} & \textbf{1.34}\\
\bottomrule
\end{tabular}
\end{table*}

As illustrated in Table~\ref{tab:vitonhd_comparison}, Morph-VTON achieves the lowest FID and KID under both paired and unpaired evaluations on the VITON-HD dataset. In the unpaired setting,Morph-VTON reduces FID by 7.8\% relative to IDM-VTON~\cite{idm} and KID by 57.4\% relative to PromptDresser~\cite{promptdresser}, the strongest baselines for the respective metrics. Thus, even when the reference garment differs from the one originally worn, the generated images more closely match the feature distribution of real try-on photographs. Morph-VTON also ranks second in paired SSIM, indicating that this distributional gain is accompanied by competitive structural fidelity in paired reconstruction.

As illustrated in Table~\ref{tab:dresscode_comparison}, the advantage is most pronounced for upper- and lower-body garments on the DressCode dataset. Relative to IDM-VTON, the strongest baseline on KID across all three categories, Morph-VTON reduces KID by 63.3\% for tops and 52.8\% for bottoms. FID follows the same pattern, and both metrics are nearly tied with IDM-VTON for dresses. These results indicate that Morph-VTON consistently improves the overall distributional quality of generated results while maintaining high structural and perceptual consistency.

\subsection{Analysis of Individualized Garment Adaptation}

\begin{figure*}
\centering
\includegraphics[width=0.86\textwidth]{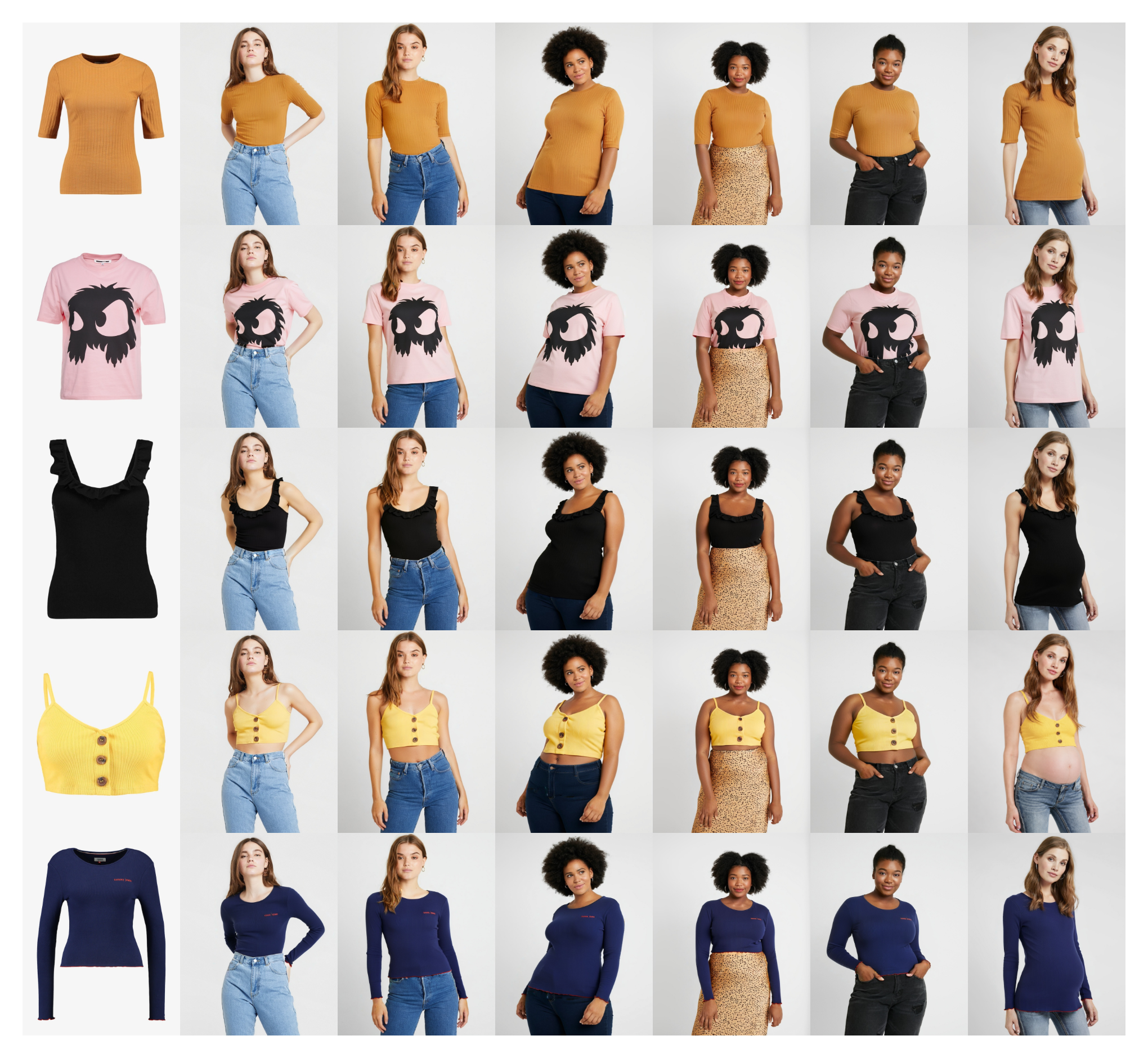}
\caption{Visualization of Morph-VTON across diverse body morphologies and garment styles.Each row shows a reference garment and its generated try-on results on subjects spanning slender, larger-bodied, and pregnant body shapes. The examples illustrate changes in garment silhouette across wearers while retaining reference garment characteristics, including color, patterns, sleeve style, and garment length category.Please zoom in for more details}
\label{fig:morphology}
\end{figure*}

Figure~\ref{fig:morphology} illustrates individualized garment adaptation from two perspectives. Each row shows how the same reference garment drapes on different wearers, and each wearer column shows how garments of different cuts drape on the same person.

In row~4, the wearers in columns~2 and~3 have similar overall builds. The cropped sleeveless top retains its hemline and front buttons in both results, yet folds are more pronounced just below the bust in column~2, while the same region appears smoother in column~3. Row~2 shows a difference at the sleeve openings of the graphic T-shirt. They appear roomier around the upper arms in columns~2 and~3 and sit closer to the arms in column~6, while the front graphic remains recognizable across wearers. Column~7 shows how garment cut affects the appearance of the same body contour. On this wearer, the fitted top in row~1 closely follows the curve of the abdomen. The loose T-shirt in row~2 still shows the abdominal contour but hangs farther from the body below it. Together, these examples illustrate the two aspects of individualized garment adaptation: the same top can exhibit different local folds across wearers, and the same wearer’s contours can remain visible to different degrees depending on the cut of the top.

\subsection{User Study}

\begin{table}
\centering
\caption{User preference selection rates (\%) across three evaluation criteria.}
\label{tab:user_study}
\setlength{\tabcolsep}{4pt}
\renewcommand{\arraystretch}{1.12}

\resizebox{\columnwidth}{!}{%
\begin{tabular}{llccc}
\toprule
Method & Venue
& \shortstack{Visual\\Realism}
& \shortstack{Garment\\Fidelity}
& \shortstack{Morphology\\Adaptation} \\
\midrule
StableVITON~\cite{stableviton}   & CVPR'24 & 19.80 & 15.60 & 16.27 \\
IDM-VTON~\cite{idm}      & ECCV'24 & 19.17 & 17.02 & 15.83 \\
OOTDiffusion~\cite{oot}  & AAAI'25 & 12.14 & 11.51 & 10.36 \\
CatVTON~\cite{catvton}       & ICLR'25 & 12.74 & 12.54 & 10.79 \\
OrthoTryOn~\cite{orthotryon}    & ECCV'26 & 13.89 & 16.47 & 15.60 \\
FitVTON~\cite{fitvton}       & arXiv’26 & 14.21 & 14.17 & 13.89 \\
\midrule
\textbf{Morph-VTON (Ours)} & -- & \textbf{66.51} & \textbf{67.94} & \textbf{67.34} \\
\bottomrule
\end{tabular}%
}
\end{table}

We asked 63 participants to evaluate 40 person--garment pairs from the unpaired VITON-HD test set. For each pair, participants viewed the target person, reference garment, and anonymized outputs from Morph-VTON and six baselines in random order. They selected one to three outputs separately for each criterion: \emph{Visual Realism} (natural appearance and absence of artifacts), \emph{Garment Fidelity} (preservation of garment style, texture, color, and details), and \emph{Morphology Adaptation} (plausibility of the garment's silhouette and drape on the target wearer).

Table~\ref{tab:user_study} reports, per criterion, the percentage of the 2,520 evaluations involving a participant and a sample in which each method was selected. Multiple selections were allowed, so rates can sum to more than 100\%. For morphology adaptation, participants selected Morph-VTON in 67.34\% of evaluations, compared with 16.27\% for StableVITON, the strongest baseline on this criterion. Morph-VTON also ranked first in garment fidelity and visual realism, indicating that participants favored both how the garment draped on the wearer and how closely it resembled the reference.

\subsection{Ablation Study}

\begin{figure}[!t]
\centering
\includegraphics[width=1.0\linewidth]{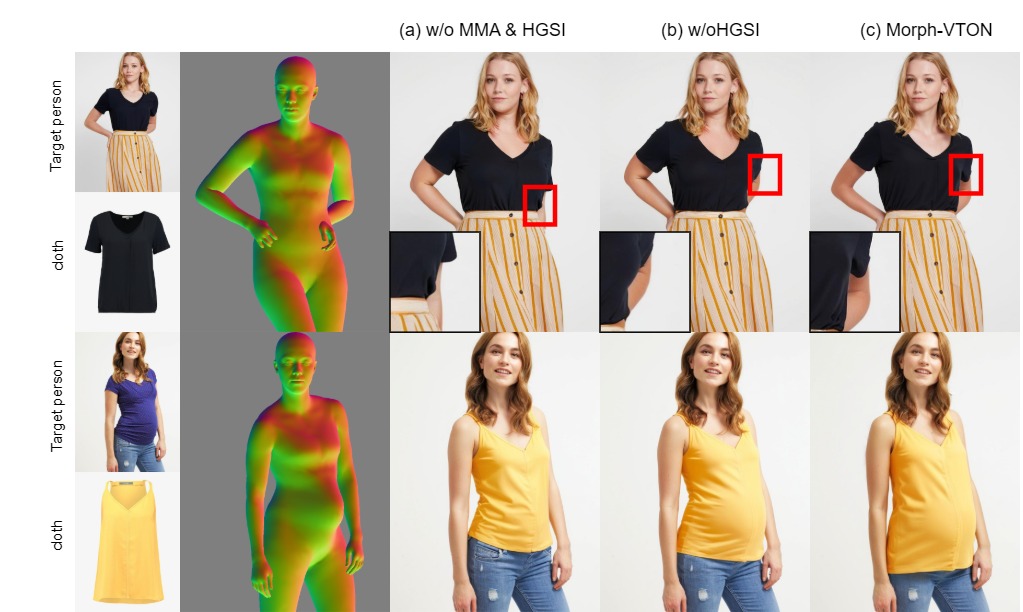}
\caption{Qualitative ablation of MMA and HGSI: (a) without both modules; (b) with MMA only; (c) full model.}
\label{fig:ablation}
\end{figure}

\begin{table}
\centering

\caption{Ablation study of MMA and HGSI on VITON-HD.
The best and second-best results are highlighted in
bold and underlined, respectively.}
\label{tab:ablation}
\setlength{\tabcolsep}{4pt}
\renewcommand{\arraystretch}{1.12}

\resizebox{\columnwidth}{!}{%
\begin{tabular}{cccccccc}
\toprule

\multirow{2}{*}{MMA}
& \multirow{2}{*}{HGSI}
& \multicolumn{4}{c}{Paired}
& \multicolumn{2}{c}{Unpaired} \\

\cmidrule(lr){3-6}
\cmidrule(lr){7-8}

& & SSIM$\uparrow$
& LPIPS$\downarrow$
& FID$\downarrow$
& KID$\downarrow$
& FID$\downarrow$
& KID$\downarrow$ \\

\midrule

\xmark & \xmark
& 0.8414 & 0.1308 & 11.601 & 0.745
& 15.152 & 1.080 \\

\xmark & \cmark
& \underline{0.8537} & 0.1181
& 5.877 & 0.673
& 8.884 & 0.900 \\

\cmark & \xmark
& 0.8535 & \underline{0.1141}
& \underline{5.690} & \underline{0.529}
& \underline{8.738} & \underline{0.851} \\

\midrule

\cmark & \cmark
& \textbf{0.8850} & \textbf{0.1060}
& \textbf{5.204} & \textbf{0.218}
& \textbf{8.432} & \textbf{0.460} \\

\bottomrule
\end{tabular}%
}

\end{table}

To assess the contributions of MMA and HGSI, we conduct an ablation study on VITON-HD. The first row of Table~\ref{tab:ablation} reports the baseline,which is trained by fine-tuning the self-attention and cross-attention layers of the main U-Net with both modules disabled. For each person--garment pair, all variants use identical person and garment descriptions, so the comparison evaluates the contribution of MMA under fixed text conditioning.

\textbf{Effect of MMA.}
Table~\ref{tab:ablation} shows that adding MMA improves all six reported scores both with and without HGSI. In particular, adding MMA to the HGSI-only variant reduces paired FID by 11.5\%, indicating that explicit geometric conditioning provides an additional benefit even when human--garment interaction is already present. Figure~\ref{fig:ablation}(a,b) illustrates the visual effect of adding MMA to the baseline with neither module. In the first row, the sleeve boundary is more clearly defined against the adjacent upper arm. The second row provides a more direct example of body-shape adaptation: with MMA, the yellow top follows the wearer's abdominal contour more closely, although it also appears tight across the lower torso.

\textbf{Effect of HGSI.}
We compare the MMA-only variant with the full model to assess the contribution of garment feature refinement when geometric guidance is already available. As illustrated in Table~\ref{tab:ablation}, adding HGSI improves all six reported scores, reducing paired and unpaired KID by 58.8\% and 45.9\%, respectively. The yellow top in the second row of Fig.~\ref{fig:ablation}(b,c) shows what changes visually. Both variants depict the wearer's abdominal contour. With MMA alone, the fabric follows this contour closely through the lower torso; with HGSI, the top falls more loosely toward the hem, consistent with the cut of the reference garment. Together, these results suggest that MMA helps the model represent the wearer's local body shape, while HGSI helps determine how closely the garment follows that shape.


\section{Conclusion}

We introduced Morph-VTON for individualized garment adaptation, using 3D body shape estimated from a single image to model how the same reference garment drapes on different wearers. Its Multi-scale Morphology-aware Adapter incorporates depth and surface normals into the person features of the denoising network. The Human--Garment Semantic Interaction module then uses these geometry-informed features to refine the spatial garment representation. Morph-VTON achieved the lowest FID and KID among the methods compared on VITON-HD and DressCode, and participants selected its results most often for both perceived body-shape adaptation and garment fidelity. Loose clothing and occlusion can obscure body contours in a single input image, making local shape estimates less reliable. Future work will account for this uncertainty when using the estimated body surface to guide garment synthesis.

\bibliographystyle{IEEEtran}
\bibliography{Morph-VTON.bib}

\clearpage
\appendices
\twocolumn[
\begin{center}
    {\Large\bfseries SUPPLEMENTARY MATERIAL}
    \vspace{0.8em}
\end{center}
]
This supplementary material provides additional details on the human geometry representation, datasets, implementation, evaluation metrics, and user study. 
\section{Additional Details of Human Geometry Representation}
Following the human geometry construction described in Section III-A, we provide further details on the preprocessing of depth and normal maps to obtain consistent geometric conditions.
\subsection{Depth Map Normalization.} The raw depth map may contain extreme values that affect the normalization range and lead to inconsistent representations. To mitigate this issue, we first identify the valid rendered region and compute the 2nd and 98th percentiles of its depth values as clipping boundaries, thereby reducing the influence of outliers. The clipped depth values are then inversely mapped to [0, 1], establishing a consistent depth convention in which surface points closer to the camera receive larger values. Furthermore, a nonlinear transformation with an exponent of 0.7 is applied to adjust the distribution of normalized depth values while preserving their relative ordering:

\[
D_{\mathrm{norm}} =
\left(
1-
\frac{
\operatorname{clip}(d,d_{\mathrm{near}},d_{\mathrm{far}})
-d_{\mathrm{near}}
}{
d_{\mathrm{far}}-d_{\mathrm{near}}+\epsilon
}
\right)^{0.7}
\]

where \(d\) denotes the original depth map, \(d_{\mathrm{near}}\) and \(d_{\mathrm{far}}\) represent the 2nd and 98th percentiles of valid depth values, respectively, and \(\epsilon\) is a small constant to prevent division by zero.
\subsection{Normal Map Processing.} For the RGB-encoded normal map, we first decode the RGB values into a three-dimensional vector field within \([-1,1]^3\). Since surface normals represent local orientations, rather than vector magnitudes, valid normal vectors are normalized to unit length to ensure consistent directional representations. Pixels with vector magnitudes below 0.5 are identified as invalid regions and excluded from subsequent geometric conditioning. Finally, a shared validity mask derived from the normal map is applied to both depth and normal maps, setting invalid regions to zero. This ensures that the two geometric conditions have consistent valid regions and remain spatially aligned with the target person image.

\section{Dataset}

We conduct experiments on two high-resolution virtual try-on datasets, VITON-HD and DressCode.
VITON-HD contains 13,679 pairs of frontal female person images and corresponding upper-body garment images, including 11,647 training pairs and 2,032 testing pairs.
DressCode consists of 53,792 person-garment pairs covering three garment categories: upper-body garments, lower-body garments, and dresses. The testing set contains 1,800 pairs for each category, resulting in 5,400 testing pairs in total.
We follow the official training and testing splits of both datasets. For DressCode, we report results separately for the three garment categories. All experiments follow the paired and unpaired evaluation protocols described in the main paper.

\section{Experimental Details}
\subsection{Baselines.}
We compare Morph-VTON against representative virtual try-on methods to evaluate its performance. On the VITON-HD dataset, the compared baselines include StableVITON, IDM-VTON, OOTDiffusion, PromptDresser, CatVTON, OrthoTryOn, FitVTON, Fit-VTO and PROMO. On the DressCode dataset, we compare Morph-VTON with StableVITON, IDM-VTON, OOTDiffusion, CatVTON and OrthoTryOn. These baselines cover representative diffusion-based virtual try-on approaches as well as fit-aware methods including Fit-VTO and FitVTON, to assess the capability of different models in modeling human–garment fitting relationships. As shown in Table I in the main text, results marked with an asterisk are taken from the original papers of the corresponding methods. For methods with publicly available pretrained weights, we adopt their officially released checkpoints; for the remaining approaches, we reproduce them following their official implementations and recommended settings.
\subsection{Implementation Details.}
 Morph-VTON is trained at a resolution of \(1024\times768\). We adopt the AdamW optimizer with an initial learning rate of \(1\times10^{-4}\) and a total batch size of 8. The model is trained for 150,000 optimization steps to learn the conditional generation process under the combined visual, textual, and geometric conditions. All experiments are conducted on two NVIDIA RTX 5880 Ada Generation GPUs. During inference, we employ 30 denoising steps to progressively generate the final virtual try-on images.
\subsection{Evaluation Metrics}
We use four metrics for quantitative evaluation: Structural Similarity Index Measure (SSIM) , Learned Perceptual Image Patch Similarity (LPIPS)  Fr\'echet Inception Distance (FID), and Kernel Inception Distance (KID) .
\textbf{SSIM.} SSIM measures structural similarity between a generated image and its ground-truth counterpart by comparing luminance, contrast, and structural information. A higher SSIM indicates greater structural similarity.
\textbf{LPIPS.} LPIPS measures perceptual distance using deep feature representations. It captures perceptual differences that may not be reflected by pixel-wise comparisons. A lower LPIPS indicates greater perceptual similarity.
\textbf{FID.} FID compares the feature distributions of generated and real images in an Inception feature space. It measures the distance between the fitted feature distributions; a lower FID indicates closer distributional similarity.
\textbf{KID.} KID measures the squared maximum mean discrepancy between generated and real image features using a polynomial kernel in the Inception feature space. A lower KID indicates a smaller distributional discrepancy.
For paired evaluation, where a ground-truth try-on image is available for each person--garment pair, we report SSIM, LPIPS, FID, and KID. For unpaired evaluation, where no sample-wise ground-truth try-on image is available, we report FID and KID. The same evaluation metrics are applied to the compared methods within each setting.

\section{Details of Qwen-based Prompt Construction}

\subsection{  Attribute Definition and Selection}

Following the LMM-driven Virtual Try-on Captioning approach of PromptDresser, we adopt a few-shot in-context learning strategy to extract structured semantic attributes from person and garment images using Qwen2.5-VL-72B-Instruct.

First, we define separate attribute sets for person and garment images according to the requirements of virtual try-on. For person images, we focus on human morphology, garment fit, personal appearance, and wearing conditions. The predefined attributes include body shape, fit of upper cloth, gender, hair length, hair style, sleeve rolling style, pose, hand pose, and tucking style. For garment images, we extract high-level semantic attributes describing the overall category and structural characteristics of the garment, including upper cloth category, upper cloth length, material, neckline, and sleeve type.
By defining these attributes in advance, we formulate image description as a structured attribute extraction task with predefined semantic categories and output formats, thereby reducing irrelevant information in textual conditioning.

\subsection{ Few-shot Exemplar Construction}

To guide the model in recognizing and describing attributes according to the predefined schema, we construct two independent few-shot exemplar sets for person and garment attribute extraction, each containing three examples. Each exemplar consists of an input image and its corresponding structured attribute annotations. The person exemplars guide the model in identifying human morphology, garment fit, appearance, pose, and wearing conditions, while the garment exemplars provide references for describing garment categories, lengths, materials, necklines, and sleeve types.

\begin{figure}[!t]
    \centering
    \includegraphics[width=\linewidth]{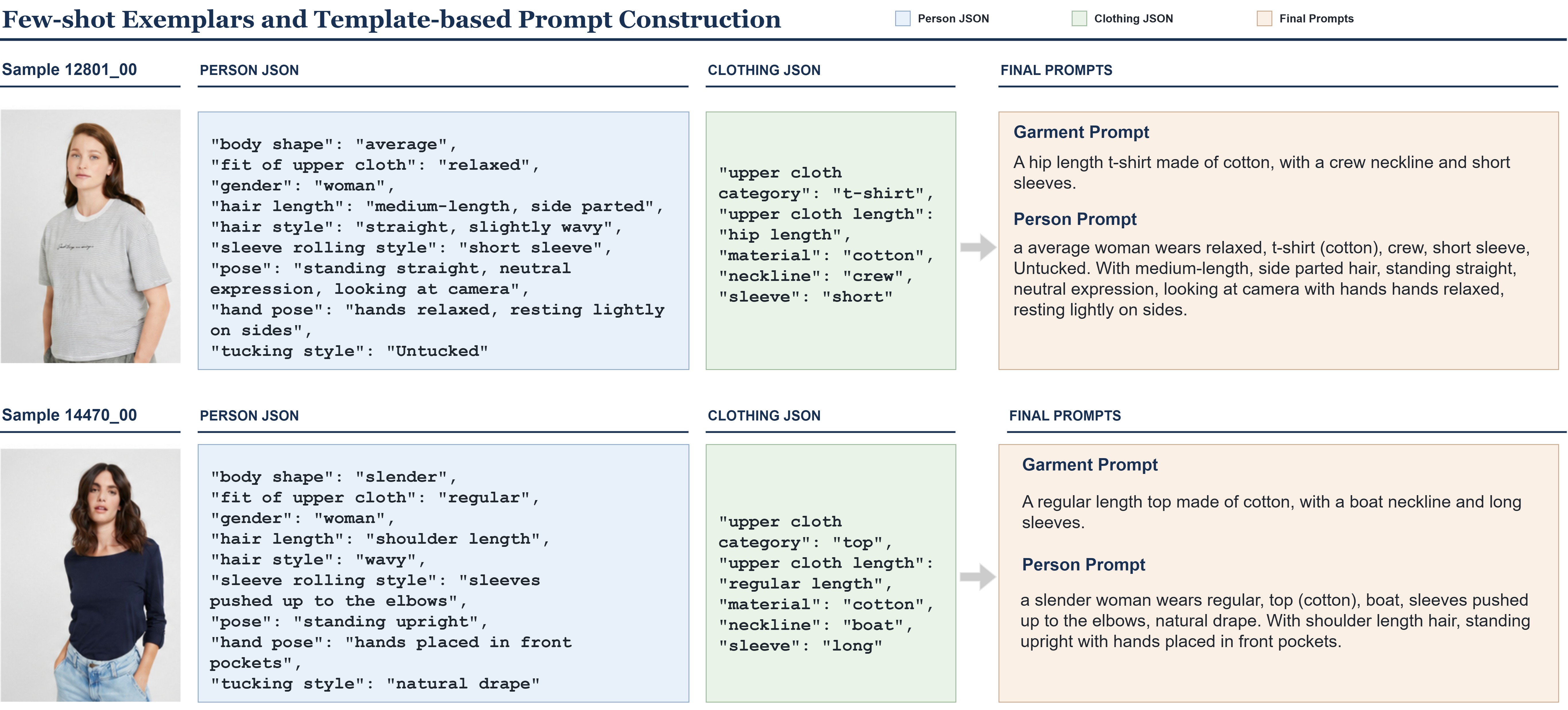}
    \caption{Few-shot exemplars with corresponding structured attributes and generated text prompts.}
    \label{fig:few-shot}
\end{figure}

Fig.\ref{fig:few-shot} illustrates two representative exemplar and its corresponding attribute annotations. For the person image, the model is expected to identify attributes such as body shape, garment fit, appearance, body pose, and wearing style. For the corresponding garment image, the model extracts garment-related information, including category, length, material, neckline, and sleeve type. These image‑annotation pairs serve as in‑context examples to guide the model in performing structured attribute extraction.

\subsection{Qwen-based Attribute Extraction }
After defining the attribute sets and constructing the exemplars, we employ Qwen2.5‑VL‑72B‑Instruct for structured attribute extraction. Separate System Prompts and User Prompts are designed for the person and garment extraction tasks.
The System Prompt specifies the model's role, attribute recognition requirements, field definitions, and JSON output format. For person images, the model is instructed to identify predefined attributes related to human morphology, appearance, pose, and wearing conditions. For garment images, the task focuses on garment categories, lengths, materials, and structural attributes.
The corresponding three few‑shot exemplars and the target image are provided in the User Prompt. By referring to the example images and their manually annotated JSON descriptions, the model identifies the attributes of the target image and generates the results in the predefined JSON format.
The two extraction tasks are performed independently to produce separate person and garment attribute records. This strategy enables consistent and structured attribute extraction across different images with the guidance of a small number of annotated examples.

\subsection{Template‑based Text Prompt Generation}

After structured attribute extraction, we convert selected person and garment attributes into two complementary textual conditions using predefined templates: Garment Prompt and Person Prompt. These templates organize the extracted attributes into concise descriptions to ensure consistent semantic conditioning.

\textbf{Garment Prompt.} The Garment Prompt is generated exclusively from the garment attributes, describing the category, length, material, neckline, and sleeve characteristics of the reference garment. Its template is defined as: A [upper cloth length] [upper cloth category] made of [material], with a [neckline] neckline and [sleeve] sleeves.

\textbf{Person Prompt.} The Person Prompt combines selected attributes from both person and garment records. Specifically, it incorporates the target person's body shape, gender, garment fit, and wearing style, together with the category, material, and neckline of the reference garment, as well as person‑side attributes including hair length, pose and hand pose. Its template is defined as: a {body shape} {gender} wears {fit of upper cloth}, {upper cloth category} ({material}), {neckline}, {sleeve rolling style}, {tucking style}. With {hair length} hair, {pose} with hands {hand pose}.

Thus, the Garment Prompt provides garment‑specific semantic information, whereas the Person Prompt establishes a semantic association between the target person's characteristics and the reference garment.

\textbf{Prompt Generation Example.}
Taking sample \texttt{12801\_00} as an example, its person attributes describe a woman with an average body shape, a relaxed garment fit, short sleeves, and an untucked wearing style. The corresponding garment attributes describe a hip‑length cotton T‑shirt with a crew neckline and short sleeves.

By filling the predefined templates with these attributes, the following textual conditions are obtained.
Garment Prompt: A hip‑length T‑shirt made of cotton, with a crew neckline and short sleeves.
Person Prompt: a average woman wears relaxed, t‑shirt (cotton), crew, short sleeve, Untucked. With medium‑length, side parted hair, standing straight, neutral expression, looking at camera with hands hands relaxed, resting lightly on sides.

These examples illustrate the different roles of the two textual conditions. The Garment Prompt preserves high‑level semantic attributes of the reference garment, whereas the Person Prompt further incorporates the target person's morphology, garment fit, and wearing conditions.
The resulting text descriptions summarize coarse‑grained person and garment attributes, providing complementary semantic conditions for the diffusion model. The same attribute extraction and prompt construction procedure is adopted during both training and inference to ensure consistent textual conditioning.

\end{document}